\pdfoutput=1
\documentclass[11pt]{article}
\usepackage[preprint]{acl}
\usepackage{times}
\usepackage{latexsym}
\usepackage[T1]{fontenc}
\usepackage[utf8]{inputenc}
\usepackage{microtype}
\usepackage{inconsolata}
\usepackage{graphicx}
\usepackage{xcolor}
\usepackage{booktabs}
\usepackage{amsmath,amssymb}
\usepackage{algorithm}
\usepackage{algpseudocode}
\usepackage{tikz}
\usetikzlibrary{arrows.meta,positioning,fit,backgrounds,shapes.geometric}
\usepackage{pifont}
\usepackage{adjustbox}
\BeforeBeginEnvironment{tikzpicture}{\begin{adjustbox}{max width=\linewidth}}
\AfterEndEnvironment{tikzpicture}{\end{adjustbox}}

\title{Self-Correcting Extraction from Handwritten Forms via External Verifiers}
\author{Costas Mavromatis \quad Vassilis N. Ioannidis \quad Nathaniel Weir \quad Chuan Lei \\
  \textbf{Kapil Singh Badesara \quad Bernie Wang \quad George Karypis} \\
  NTT DATA AIVista}

\begin{document}
\maketitle

\begin{abstract}
In production intelligent document processing (IDP), extraction determines
whether a downstream business process can proceed. In insurance servicing,
handwritten identity fields must reconcile with a carrier's system of record
(SoR) before a transaction can auto-advance rather than enter human review, so
a single misread character can turn a processable document into a
manual-review case. We present Self-Correcting IDP, a verifier-guided
extraction loop for documents whose critical fields must satisfy a downstream
business check. After an initial read, the model revisits the fields that fail
validation, re-reads them on the page image, proposes a bounded set of
plausible alternate reads, and tests them against a verifier that returns
match/no-match verdicts without revealing stored values. In a controlled
production pilot on 172 low-confidence documents, where the verifier is a carrier SoR with more than two million records, the
loop increased auto-advance by 29 percentage points (88\% relative) and mean
anchor exact match by 28\%, relative to the same single-shot reader and
business gate. Offline, across five model backends, it reaches 93.2--97.6\%
field exact match, versus at most 76.2\% for single-pass extraction. On 100
synthetic two-million-record databases, it raises correct-record acceptance
from 69\% to 95\% with wrong-record acceptance below 1\%.
\end{abstract}

\section{Introduction}\label{sec:intro}
\begin{figure}[t]
  \centering
  \setlength{\fboxsep}{0pt}\setlength{\fboxrule}{0.4pt}%
  \fbox{\includegraphics[width=0.62\columnwidth]{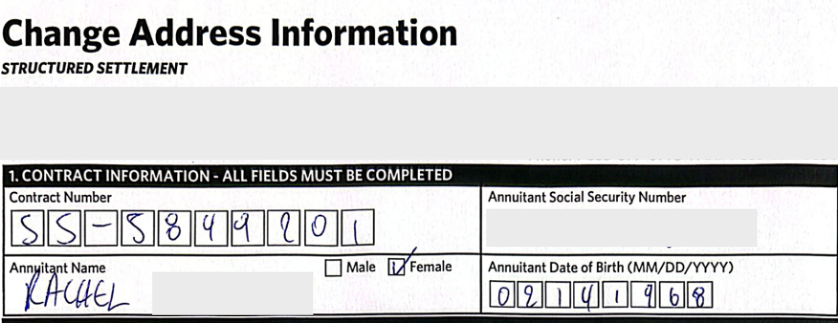}}%
  \\[5pt]
  \begin{tikzpicture}[
    >=Latex, font=\scriptsize,
    box/.style={draw, rounded corners=2pt, align=center, inner sep=2.5pt, fill=white},
    db/.style={draw, rounded corners=2pt, align=center, inner sep=2.5pt, fill=black!7},
    good/.style={draw=green!55!black, fill=green!14, rounded corners=2pt,
                 align=center, inner sep=2.5pt},
    bad/.style={draw=red!65!black, fill=red!12, rounded corners=2pt,
                align=center, inner sep=2.5pt},
    amber/.style={draw=orange!75!black, fill=orange!16, rounded corners=2pt,
                align=center, inner sep=2.5pt},
    lban/.style={rounded corners=2pt, align=center, inner sep=2.5pt,
                 font=\scriptsize\bfseries, text=white, fill=red!55!black},
    rban/.style={rounded corners=2pt, align=center, inner sep=2.5pt,
                 font=\scriptsize\bfseries, text=white, fill=green!45!black},
    lab/.style={font=\tiny\itshape, text=black!55},
    arr/.style={->, semithick},
  ]
    \node[box, text width=0.62\columnwidth] (read)
      {Initial extractor read: \texttt{contract\#}=\,%
       {\color{red!70!black}\texttt{55}}\texttt{-5849201}};

    \node[lban, below=7mm of read.south, xshift=-0.27\columnwidth,
          text width=0.30\columnwidth] (lh) {Single-pass baseline};
    \node[amber, below=5.5mm of lh, text width=0.30\columnwidth] (lq)
      {failed SoR\\ lookup};
    \node[bad, below=5.5mm of lq, text width=0.30\columnwidth] (lmr)
      {manual review \ding{55}};

    \node[rban, below=7mm of read.south, xshift=0.27\columnwidth,
          text width=0.34\columnwidth] (rh) {Self-Correcting agent \emph{(ours)}};
    \node[box, below=2mm of rh, text width=0.34\columnwidth] (r1)
      {propose \texttt{\{\dots,\,SS-5849201\}}};
    \node[db,  below=2.5mm of r1, text width=0.34\columnwidth] (r2)
      {binary verifier\\[3pt]
       {\tiny SoR (excerpt):}\\
       {\tiny\ttfamily\bfseries Rachel\ \ \ \,SS-5849201}\\
       {\tiny\ttfamily Daniel\ \ \ \,ABO0012849}\\
       {\tiny\ttfamily\color{orange!70!black}Rachel\ \ \ \,55-5848201}};
    \node[good,below=2.5mm of r2, text width=0.34\columnwidth] (r3)
      {\texttt{found} $\Rightarrow$ \textbf{verified}\\ auto-advance \ding{51}};

    \begin{scope}[on background layer]
      \node[fill=red!4,   rounded corners, fit=(lh)(lq)(lmr),
            inner sep=1.8mm] {};
      \node[fill=green!5, rounded corners, fit=(rh)(r1)(r2)(r3), inner sep=1.8mm] {};
    \end{scope}

    \draw[arr] (read.south) -- (lh.north);
    \draw[arr] (read.south) -- (rh.north);
    \draw[arr] (lh.south) -- (lq.north);
    \draw[arr] (lq.south) -- (lmr.north);
    \draw[arr] (r1) -- (r2);
    \draw[arr] (r2) -- (r3);
    \draw[arr] (r2.west) to[out=160,in=200]
      node[lab, left]{\texttt{not\_found}} (r1.west);
  \end{tikzpicture}
  \caption{Example correction on a handwritten contract number. The initial
  extractor read mistakes the leading \texttt{SS} for \texttt{55}. In a
  single-pass flow (left), the failed system-of-record (SoR) lookup only
  determines routing: the document goes to manual review. Self-Correcting IDP
  (right) reuses the same lookup as feedback. The extractor proposes
  alternatives, the verifier returns \texttt{found} or
  \texttt{not\_found}, and the accepted candidate becomes a verified
  read used by the auto-advance gate. }
  \label{fig:example}
\end{figure}
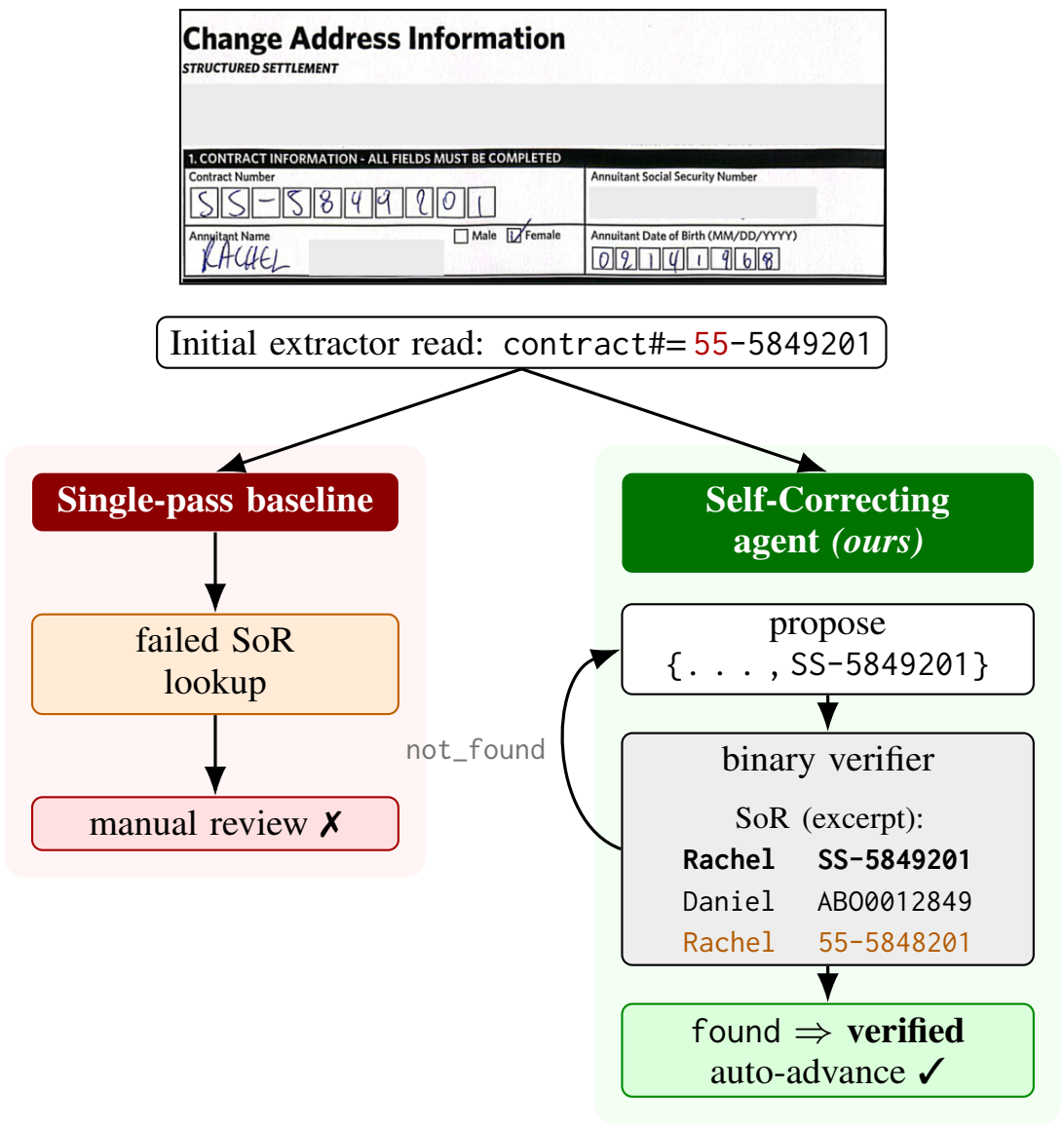

Intelligent document processing (IDP) systems convert scanned pages and
hand-filled forms into structured fields for downstream tasks, with recent
optical character recognition (OCR), layout-aware models, and vision-language
models (VLMs) advancing form understanding
\citep{tesseract,layoutlm,layoutlmv3,donut,docvqa}. In production IDP,
extraction matters because it determines whether the workflow can move
forward. In insurance servicing, a form usually carries a few identity
anchors, such as policy number, social security number (SSN), name, and date
of birth (DOB), that determine whether the transaction can be linked to the
carrier's system of record (SoR). If the anchors reconcile, the transaction
can auto-advance to the next queue; if they do not, it goes to
human-in-the-loop (HITL) review.

At production scale, that review rate is a primary cost driver of IDP systems,
and a common failure mode can raise it: a single misread character in a
hand-filled identifier, such as an \texttt{S} read as \texttt{5}, can send the
full document to costly manual review. In that review process, human
\textit{indexers} typically compare submitted values against the SoR to decide
whether the document was simply misread by the IDP model or cannot proceed
under the business rules.

We present \textbf{Self-Correcting IDP}, a verifier-guided extraction loop for
documents whose extracted fields must satisfy a downstream business check
before the case can proceed. When a single-pass read fails that check, the
usual system can only route the document to review. Self-Correcting IDP instead
asks whether the failed read may be a document-reading error: the extractor
goes back to the document, proposes a set of plausible alternate reads, and
tests those candidates against the same verifier that would otherwise be used
after extraction. In insurance servicing, this verifier is the carrier's SoR,
matching the lookup logic that human indexers already use during review.
Figure~\ref{fig:example} shows this workflow. The initial read mistakes
\texttt{SS} for \texttt{55}, and the agent proposes contract-number candidates
until \texttt{SS-5849201} matches the correct record. The verifier returns only
an exact match/no-match decision, not the stored target value; the agent is
prompted to propose corrections by re-reading the document image.
Figure~\ref{fig:example} also illustrates that the initial prediction
\texttt{55-5849201} could match an unrelated record, \texttt{55-5848201},
under fuzzy matching criteria.

We deploy Self-Correcting IDP in US insurance servicing, where a form can move
forward only when a set of handwritten anchors (policy/contract number, SSN,
owner name, and DOB) can be reconciled with the customer's SoR. This database
contains more than $2\times10^6$ records and serves as the production verifier
through a narrow boolean API returning match/no-match verdicts for proposed
anchor reads. A group match checks whether the proposed anchors co-occur in
the same record; only those same-record matches can support auto-advance
(Section~\ref{sec:deploy}).

\paragraph{Contributions.}
\begin{itemize}
\item \textbf{Verifier-guided IDP system design.} Critical extracted fields
      must satisfy downstream business checks before a document can proceed.
      We introduce
      \textbf{Self-Correcting IDP}, an agent that proposes bounded alternate
      reads, tests them through verifier calls, and gates auto-advance on a
      same-entity group match
      (Sections~\ref{sec:problem} and~\ref{sec:method}).
\item \textbf{Benchmark and pilot evidence for verifier-guided correction.}
      Across five backends, the loop reaches 93.2--97.6\% offline field
      exact match, versus at most 76.2\% single-pass. On deployment data, a pool of
      low-confidence documents flagged for manual review, it raises mean
      anchor exact match by $28\%$ and, in the controlled production pilot,
      raises auto-advance by $29$ percentage points ($88\%$ relative) over
      the same single-shot reader and business gate
      (Tables~\ref{tab:production} and~\ref{tab:architecture}).
\item \textbf{Database verification.}
      On 100 synthetic two-million-record databases sampled from US
      population statistics, self-correction raises correct-record acceptance
      from 69\% to 95\%, while wrong-record acceptance rises from 0.20\% to
      0.75\%. Stricter three-field groups lower it to 0.49\%, and a
      database-selected subset of the deployed groups keeps 94.3\% with
      6$\times$ fewer queries. We also report
      deployment testing and a human audit (Sections~\ref{sec:deploy}
      and~\ref{sec:fp}).
\end{itemize}

\section{Related Work}\label{sec:related}
\paragraph{IDP and handwriting recognition.}
Document readers improve extraction \citep{layoutlmv3,donut,trocr}; we use
downstream validation as feedback to re-read failed fields.
Appendix~\ref{app:related-idp} reviews recognition, synthetic handwriting,
and record linkage.

\paragraph{Verifier-in-the-loop generation.}
Self-feedback \citep{selfrefine,reflexion} and tool-grounded critique
\citep{critic} support revision. Our application uses explicit business
predicates rather than generated critiques or learned rewards;
Appendix~\ref{app:related-verifiers} discusses the broader paradigm.

\paragraph{Selective prediction and business-process validation.}
Our operational acceptance checks complement confidence-based abstention
\citep{geifman,angelopoulos}. Appendix~\ref{app:related-selective} discusses
this distinction and uncertainty-based methods.

\section{Problem Setting}\label{sec:problem}
Given document $D$ and critical fields $F$, the system extracts
$\hat F=\{(f,v_f):f\in F\}$. A separate business gate uses verified policy
number, SSN, owner name, and DOB to recommend auto-advance or HITL review.

\section{The Self-Correcting IDP Agent}\label{sec:method}
\subsection{The correction loop}
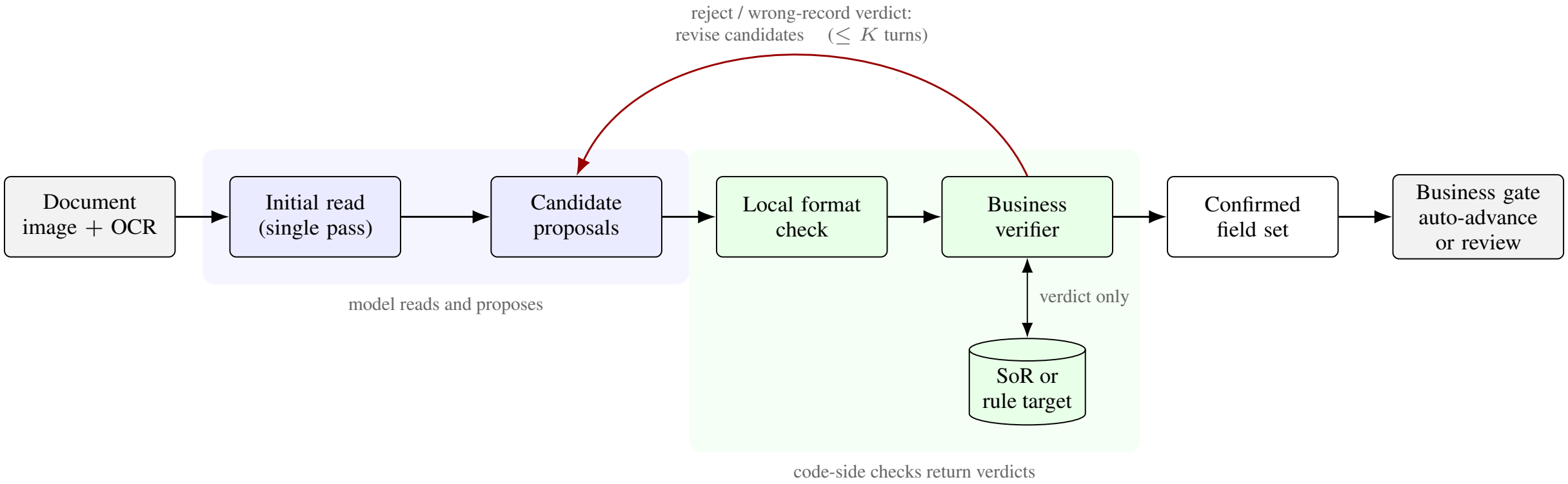
\begin{figure*}[t]
  \centering
  \begin{tikzpicture}[
    >=Latex, font=\scriptsize, node distance=6mm,
    base/.style={draw, rounded corners=2pt, align=center, inner sep=3pt,
                 text width=17mm, minimum height=9mm},
    io/.style={base, fill=black!5},
    model/.style={base, fill=blue!8},
    ver/.style={base, fill=green!9},
    dbc/.style={cylinder, shape border rotate=90, aspect=0.22, draw,
                fill=green!9, align=center, inner sep=2pt,
                minimum width=13mm, minimum height=9mm},
    a/.style={->, semithick},
    la/.style={font=\tiny, text=black!60},
  ]
    \node[io] (doc) {Document\\ image $+$ OCR};
    \node[model, right=of doc] (init) {Initial read\\ (single pass)};
    \node[model, right=10mm of init](prop) {Candidate\\ proposals};
    \node[ver,   right=of prop] (fmt) {Local format\\ check};
    \node[ver,   right=of fmt] (sor) {Business\\ verifier};
    \node[base,  right=of sor] (wb) {Confirmed\\ field set};
    \node[io,    right=of wb] (gate) {Business gate\\ auto-advance\\ or review};
    \node[dbc,   below=9mm of sor] (db) {SoR or\\ rule target};

    \begin{scope}[on background layer]
      \node[fill=blue!4, rounded corners, fit=(init)(prop), inner sep=3mm,
            label={[la]below:model reads and proposes}] {};
      \node[fill=green!4, rounded corners, fit=(fmt)(sor)(db), inner sep=3mm,
            label={[la]below:code-side checks return verdicts}] {};
    \end{scope}

    \draw[a] (doc) -- (init);
    \draw[a] (init) -- (prop);
    \draw[a] (prop) -- (fmt);
    \draw[a] (fmt) -- (sor);
    \draw[a] (sor) -- (wb);
    \draw[a] (wb) -- (gate);
    \draw[<->] (sor) -- (db) node[la, midway, right]{verdict only};
    \draw[a, red!60!black] (sor.north) to[out=115, in=65]
      node[la, above, align=center]
      {reject / wrong-record verdict:\\
       revise candidates \quad($\le K$ turns)} (prop.north);
  \end{tikzpicture}
  \caption{The framework of self-Correcting IDP. The
  model first produces a single-pass read and then proposes bounded candidate
  sets only for fields that fail verification. Code-side checks first
  canonicalize or reject each candidate, then query a business-process verifier
  that returns match/no-match verdicts. A candidate is accepted only if it can
  establish the configured record context or match the same record as already
  confirmed anchors; otherwise the verdict is added to the feedback history and
  the model tries another read. The final business gate uses the confirmed field
  set to auto-advance the document or route it to review. }
  \label{fig:framework}
\end{figure*}

An extractor $M$ reads the full page image $D$ and OCR text $D_{\rm ocr}$,
then verifies its initial values (Figure~\ref{fig:framework}). On failure,
each correction turn receives unresolved fields $T_t$, current extraction
$\hat F$, and fieldwise candidate/verdict history $H_t$. It re-reads the image
and returns ordered alternatives, which are combined with useful historical
values for verification. Confirmed fields need no further read; the loop stops
when the business gate succeeds or after $K=3$ correction rounds.
Confusables such as \texttt{S/5} are in-context hints, not a fixed edit grammar.
Algorithm~\ref{alg:agent} gives the correction loop;
Appendix~\ref{app:method} provides the prompt and detailed verifier procedure.

\begin{algorithm}[t]
\caption{Self-correcting extraction.}
\label{alg:agent}
\small
\begin{algorithmic}[1]
\Require $D,D_{\rm ocr},F$, extractor $M$, turn budget $K$
\State $\hat F\gets M(D,D_{\rm ocr},F)$; $H\gets[\,]$
\State $C_0\gets\{f:[\hat F[f]]\mid f\in F\}$
\State $(\hat F,H)\gets\textsc{VerifyGroup}(C_0,H,\hat F)$
\For{$t=1,\ldots,K$}
  \If{$\textsc{Gate}(\hat F,H)$} \State \textbf{break} \EndIf
  \State $T\gets\textsc{UnverifiedFields}(F,H)$
  \State $I_t\gets\{D,D_{\rm ocr},T,\hat F,H\}$
  \State $C\gets M.\textsc{propose}(I_t)$
  \State $(\hat F,H)\gets\textsc{VerifyGroup}(C,H,\hat F)$
\EndFor
\State \Return $(\hat F,H)$
\end{algorithmic}
\end{algorithm}

\subsection{The verifier}\label{sec:verifier}
The verifier canonicalizes or rejects formats, then checks an authoritative
business predicate. Given candidate assignment $x$ and SoR $\mathcal R$, a
verification group $g$ requires its fields to match jointly:
\begin{equation}
\mathcal M_g(x)=\{r\in\mathcal R:r[f]=x_f\ \forall f\in g\}.
\label{eq:group-match}
\end{equation}
Thus policy+SSN must occur on the \emph{same} record. For available-field schema
$s$, family $\mathcal G_s$ permits only connector-supported groups with all
fields present and format-valid. Acceptance requires at least
one unique group match and agreement among all unique matches. Zero or
multiple matches contribute no evidence; conflicting record IDs cause
abstention. Fields are ANDed within a group, while groups offer alternative
acceptance routes subject to record agreement. Missing fields do not
disqualify a form if another supported group identifies it, but never
weaken a selected conjunction.

The interface returns \texttt{found}, \texttt{not\_found},
\texttt{rejected\_format}, or \texttt{exists\_wrong\_record}, the latter
indicating conflict with established record context. These verdicts expose no
stored values and confirm only queried fields.

Testing alternative reads can match a real but unintended record: a misread
policy number may be another valid policy. A joint policy+SSN group rejects
that match, but loses correct records when the SSN is misread or absent.
Section~\ref{sec:fp} studies this trade-off.

\section{Production Deployment}\label{sec:deploy}\label{sec:deploy-results}
In production, the agent uses GPT-5.5 and operates asynchronously for three
anonymized insurance carriers.

\paragraph{Verifier configuration.}
The deployed verifier checks eight groups: $P$, $PS$, $PFL$, $PL$, $PD$,
$PSFL$, $PSD$, and $PSDFL$, where $P,S,D,F,L$ denote policy, SSN, DOB, first
name, and surname. The policy singleton establishes record context, and the
other seven groups are anchored on policy. An SSN-only group was removed
during configuration testing after a phone-to-SSN false match. The carrier's
business gate then permits auto-advance when policy+SSN, or at least three
present anchors, match the same record; owner name counts as one anchor.

\begin{table}[t]
\centering
\small
\begin{tabular}{@{}lrr@{}}
\toprule
Metric & Single-shot & Agent \\
\midrule
Policy-number exact & 42\% & 67\% \\
SSN exact & 69\% & 81\% \\
DOB exact & 88\% & 100\% \\
Owner-name exact & 59\% & 83\% \\
Mean anchor exact & 65\% & 83\% \\
Mean anchor relative gain & --- & +28\% \\
\midrule
Auto-advanced forms & 57 & 107 \\
Routed to human review & 115 & 65 \\
Auto-advance & 33\% & 62\% \\
\quad 95\% interval & [26,40]\% & [55,70]\% \\
Auto-advance gain & --- & +29 pp / +88\% \\
Rate-ratio 95\% interval & --- & [1.60,2.29] \\
Latency (s), median / p90 & --- & 198 / 397 \\
\bottomrule
\end{tabular}
\caption{Controlled pilot on 172 low-confidence forms with the same business
gate. Exact match is against human-audited values for present anchors; means
and gains are rounded.
The rate-ratio interval uses 5,000 document bootstrap resamples.
Single-shot latency is unreported.}
\label{tab:production}
\end{table}

\paragraph{Controlled pilot.}
The June 30--July 20, 2026 pilot evaluates 172 documents below the customer's
0.85 OCR-grounding confidence threshold. Human auditors provided reference
values for all 172 documents, against which anchor exact match is measured.
With the reader, documents, verifier,
and gate fixed, self-correction raises auto-advance from 33\% to 62\%, a
29-point gain (88\% relative; Table~\ref{tab:production}). Results are pooled
because carrier-specific rates are confidential. The pilot targets
low-confidence forms rather than the broader offline population; policy
numbers remain its hardest anchor, and 65 documents still require review. The
asynchronous workflow tolerates the reported latency. Auto-advance measures
passage of the gate.

\paragraph{Estimated impact.}
We estimate that about 20\% of handwritten production forms are
low-confidence; the remaining 80\% are medium- or high-confidence. For those,
the carrier observes approximately 84\% auto-advance with single-shot
extraction versus 96\% with self-correction. Weighting by these shares,
self-correction adds $0.2\times0.29+0.8\times0.12\approx0.154$ auto-advances
per handwritten form. At an estimated \$3 per manual review, this avoids about
\$0.46 of review labor per form, or about \$0.38 net of the additional
\$0.087 self-correction cost of GPT-5.5 (Table~\ref{tab:architecture}).

\paragraph{Audit.}
The carrier's SoR contains more than two million records. As part of User
Acceptance Testing (UAT), human auditors manually reviewed 150 auto-advanced
medium- and high-confidence forms under the final configuration and found no
false auto-advances. Assuming accurate reviews and independent,
representative sampling, the one-sided 95\% upper confidence bound on the
false-auto-advance rate is 1.98\%.

\section{Offline Evaluation}\label{sec:evaluation-results}\label{sec:results}\label{sec:extraction}
We compare extraction accuracy and cost on the 204 offline forms, then
candidate generation under matched budgets.

\paragraph{Offline forms.}
We generated 120 labeled forms (P1) from customer templates using VATr++
\citep{vatrpp,vatr}. The vendor set (P2) contains 84 human-completed forms
from 11 templates with fabricated identities. Reference verifiers use
annotated values for these forms. The extraction benchmarks therefore
measure recovery of correct candidate values, not discrimination among
millions of potentially conflicting records.

\paragraph{Models and measurements.}
Five GPT and Claude backends use VLM-only, OCR+LLM, OCR+VLM, or the full
verifier-guided agent. Images are rendered at 144 DPI; OCR comes from Azure
AI Document Intelligence \citep{azuredocai} or Amazon Textract
\citep{awstextract}. Field exact match is canonicalized and reported as a
five-trial mean. Historical inference costs use recorded model tokens and OCR
pages.

\subsection{Extraction Accuracy and Cost}
\paragraph{Accuracy across backends.}
Table~\ref{tab:architecture} compares four extraction configurations on the
204 offline forms. Self-correction improves all five backends, reaching
93.2--97.6\% field exact match versus at most 76.2\% for single-pass
extraction. For GPT-5.4, accuracy rises from 73.4\% with OCR+VLM to 94.4\%
with the agent; GPT-5.5 reaches the highest agent accuracy at 97.6\%.

\paragraph{Inference cost.}
On the pooled suite, GPT-5.4 costs \$0.033 per document for OCR+VLM versus
\$0.075 for the agent; GPT-5.5 costs \$0.052 versus \$0.139
(Table~\ref{tab:cost}). These historical all-in estimates include OCR, model
calls and retries, and platform overhead, excluding human review and fixed
deployment costs.

\begin{table*}[t]
\centering
\small
\setlength{\tabcolsep}{6pt}
\begin{tabular}{@{}lrrrrrrrr@{}}
\toprule
& \multicolumn{2}{c}{VLM only} & \multicolumn{2}{c}{OCR+LLM} &
\multicolumn{2}{c}{OCR+VLM} & \multicolumn{2}{c}{Agent} \\
\cmidrule(lr){2-3}\cmidrule(lr){4-5}\cmidrule(lr){6-7}\cmidrule(l){8-9}
Model & Acc. & Cost & Acc. & Cost & Acc. & Cost & Acc. & Cost \\
\midrule
GPT-5.4 & 60.9 & 0.019 & 69.6 & 0.032 & 73.4 & 0.033 & 94.4 & 0.075 \\
GPT-5.5 & 70.4 & 0.035 & 70.2 & 0.038 & 73.0 & 0.052 & 97.6 & 0.139 \\
Sonnet 4.6 & 71.9 & 0.013 & 65.7 & 0.029 & 74.6 & 0.033 & 96.3 & 0.079 \\
Opus 4.7 & 75.6 & 0.028 & 65.0 & 0.039 & 76.2 & 0.056 & 93.8 & 0.147 \\
Opus 4.8 & 73.0 & 0.026 & 63.3 & 0.037 & 71.5 & 0.053 & 93.2 & 0.135 \\
\bottomrule
\end{tabular}
\caption{Field exact-match accuracy (Acc., \%) and all-in inference cost
(Cost, USD per document) on 204 offline forms. Accuracy is a five-trial mean;
costs include OCR, model calls and retries, and platform overhead.
The agent uses OCR, the image, and reference-verifier feedback.}
\label{tab:architecture}
\label{tab:cost}
\end{table*}

\begin{table*}[t]
\centering
\small
\setlength{\tabcolsep}{7pt}
\begin{tabular}{@{}lrrr@{}}
\toprule
Method & \shortstack{Field exact\\match (\%)} &
\shortstack{Avg. candidates\\per field} &
\shortstack{Avg. verifier checks\\per field} \\
\midrule
One-shot, fixed three checks & 63.5 & 3.00 & 3.00 \\
Iterative, binary feedback & 64.6 & 1.78 & 1.51 \\
Iterative, mismatch-position feedback & 72.2 & 1.71 & 1.56 \\
\bottomrule
\end{tabular}
\caption{Three-candidate comparison. Averages include the initial read and
already-correct fields. Candidate counts include repeats; one-shot checks all
slots, while iteration deduplicates checks and stops early.}
\label{tab:alternatives}
\end{table*}

\begin{table*}[t]
\centering
\small
\setlength{\tabcolsep}{7pt}
\begin{tabular}{@{}lrrrr@{}}
\toprule
& \multicolumn{2}{c}{Cap: 10 checks/field} &
\multicolumn{2}{c}{Cap: 100 checks/field} \\
\cmidrule(lr){2-3}\cmidrule(l){4-5}
Method & Exact match (\%) & Avg. checks & Exact match (\%) & Avg. checks \\
\midrule
Random full edits, $d\le1$ & 71.7 & 3.590 & 79.2 & 24.993 \\
Random full edits, $d\le2$ & 70.9 & 3.624 & 71.0 & 29.772 \\
Random full edits, $d\le5$ & 70.8 & 3.625 & 70.8 & 29.875 \\
Confusable edits, $d\le1$ & 75.3 & 2.760 & 75.7 & 3.117 \\
Confusable edits, $d\le2$ & 72.6 & 2.868 & 81.3 & 10.288 \\
Confusable edits, $d\le5$ & 71.1 & 2.929 & 73.3 & 21.095 \\
\midrule
Self-correction & 82.6 & 2.722 & 83.3 & 3.104 \\
\bottomrule
\end{tabular}
\caption{Budget-matched policy-number/SSN exact match and mean checks per
field on 84 hand-filled forms. Fuzzy results average 1,000 sampling seeds.
Checks include the initial value and stop after a match; the budget is a
ceiling, not the number of checks charged to every field.}
\label{tab:budget-fuzzy}
\end{table*}

\subsection{Budget-Matched Comparisons}\label{sec:alternatives}
These experiments measure how much the verifier feedback itself contributes
under matched budgets. Both use the offline verifier, so they measure recovery
of the correct value rather than wrong-record acceptance; their fields and
budgets differ from Table~\ref{tab:architecture}.
\paragraph{Matched three-candidate budget.}
We evaluated three methods on the same 84 hand-filled forms (288 fields),
using GPT-5.4 with VLM-only input. Each method can propose at most three
values for a field. The one-shot baseline proposes all three values at once
and checks each against the verifier. The iterative methods propose one value,
receive feedback, and propose another only if verification fails, stopping
after a match or three attempts, including the initial read. We compare binary
match/no-match feedback with richer feedback identifying which character
positions differ. With the same maximum of three attempts per field,
binary-feedback iteration approximately halves verifier checks
(Table~\ref{tab:alternatives}). Richer feedback improves exact match by 8.7
percentage points over the one-shot baseline; because the production verifier
does not return positions, this is an offline ablation.

\paragraph{Matched fuzzy-check budgets.}
We compare fuzzy expansion and self-correction on the same 84 hand-filled
forms, restricting evaluation to policy-number and SSN fields and using the
same initial model (Table~\ref{tab:budget-fuzzy}). Each method has a maximum
budget of 10 or 100 checks per field and stops checking a field once it
verifies. Fuzzy expansion uniformly samples distinct candidates from either
the full edit pool or the confusable-character rules used in our agent's
prompt. Self-correction instead re-reads the full document image and uses
binary feedback across up to three correction rounds, with no additional
reasoning; its proposal schedule allows at most 30 checks.

Under the 10-check ceiling, self-correction improves exact match by 7.3
percentage points over the strongest fuzzy baseline while using slightly fewer
checks. Under the 100-check ceiling, it improves exact match by 2.0 points
while using approximately 70\% fewer checks. Fuzzy expansion also requires
configured edit rules and does not extend directly to fields such as names or
addresses, where conventions and abbreviations are not captured by a fixed set
of character edits.

\begin{table}[t]
\centering
\small
\setlength{\tabcolsep}{3pt}
\begin{tabular}{@{}lrrrrr@{}}
\toprule
& \multicolumn{2}{c}{Single-shot} & \multicolumn{2}{c}{Corrected} & \\
\cmidrule(lr){2-3}\cmidrule(lr){4-5}
Groups & Correct & Wrong & Correct & Wrong & Queries \\
\midrule
8 + SSN-only & 68.62 & 0.22 & 94.81 & 0.81 & 17.63 \\
Deployed 8 & 68.63 & 0.20 & 94.85 & 0.75 & 17.04 \\
3-field only & 67.65 & 0.00 & 94.61 & 0.49 & 9.62 \\
Selected & 68.08 & 0.15 & 94.28 & 0.68 & 2.88 \\
\bottomrule
\end{tabular}
\caption{Record-level outcomes (\%) on the 204 offline forms, averaged over 100
synthetic two-million-record databases. Correct/Wrong: the form is accepted
for its own record or for a different record. The first three rows run from
a more lenient to a stricter fixed group set; Selected uses at most three
deployed groups chosen on held-out folds. Queries are distinct group queries per form after correction,
including the initial read.}
\label{tab:verification-evidence}
\end{table}

\section{Database Verification}\label{sec:fp}
The deployed verifier checks all eight groups (Section~\ref{sec:deploy}). We
ask how often a corrected read is accepted for the wrong record, and whether a
smaller set of groups, selected for the target database, suffices.

\paragraph{Setup.}
We simulate verification on 100 synthetic databases of two million records
each, using the GPT-5.4 predictions for the 204 offline forms: the initial
read and the correction candidates the agent proposed. Each database keeps the 130 source identities of the
forms and samples the remaining records from US population statistics: policy
numbers follow the source formats, first names follow SSA frequencies by birth
year and sex, surnames follow Census counts, and birth dates follow Census
adult age distributions (Appendix~\ref{app:protocol}). A misread can therefore
match a plausible unrelated record. Using five identity-disjoint folds, we
select for each form schema the set of at most three groups that maximizes
correct-record acceptance on the other folds, subject to a 5\% wrong-record
cap, breaking ties toward fewer wrong acceptances and then fewer groups.
Selection is offline; the LLM neither selects groups nor writes SQL. The
simulation stops at the first accepted record, correct or wrong.

\paragraph{Results.}
With the deployed eight groups, self-correction raises correct-record
acceptance from 68.6\% to 94.9\%, while wrong-record acceptance rises from
0.20\% to 0.75\% (Table~\ref{tab:verification-evidence}). Group strictness
controls this trade-off. Restoring the SSN-only group that production removed
raises wrong records to 0.81\%. Keeping only the three-field groups ($PFL$,
$PSD$, $PSFL$, $PSDFL$) halves the queries at nearly the same correct
acceptance (94.6\%) and leaves a single wrong form: its crossed-out policy
number belongs to the same owner's other policy. Selected groups, most often
the policy singleton, keep 94.3\% with 2.9 instead of 17.0 queries per form;
allowing groups without policy, such as SSN+DOB, raises correct acceptance to
97.2\% at the same wrong-record rate. These synthetic rates guide
configuration but do not estimate production risk.

\section{Conclusion}
Self-Correcting IDP uses downstream business checks to revisit failed fields
without receiving stored SoR values. It improves extraction across five
backends and increases auto-advance in the controlled insurance pilot
(Tables~\ref{tab:architecture} and~\ref{tab:production}). Budget-matched
comparisons show that iteration concentrates verification effort on
unresolved fields (Tables~\ref{tab:alternatives} and~\ref{tab:budget-fuzzy}).

On realistic synthetic databases, self-correction adds about 26 correct-record
acceptances per 100 forms but only about one wrong one per 200; stricter
groups reduce wrong records further, and a database-selected subset of the deployed groups keeps
nearly all correct acceptances with 6$\times$ fewer queries.

\section*{Limitations}
Our approach relies on an authoritative SoR, which may not be available or
accessible in every application. In its absence, formatting checks alone
cannot establish record identity. Finally, the verification
analysis is tied to record verification, where candidates are accepted only
when they agree with the same retrieved record. Other verifier designs can
still benefit from the propose-and-check loop, but each requires its own
analysis of accidental matches, verifier errors, and process-specific failure modes.

\section*{Ethical Considerations}
The IDP agent does not retrieve database records or receive stored values;
it submits candidate readings of fields present in the form for SoR
confirmation and receives only verdicts. Sensitive page images and OCR text
are processed by commercial OCR and GPT-5.5 endpoints under zero-data-retention
terms.
Bounded correction rounds and same-record checks do not eliminate wrong-record
matches or membership-disclosure risks; unresolved cases require human review,
and confirmation does not establish transaction authorization. Offline
experiments use fabricated identities. Residual errors and review rates should
be monitored for unequal delays across names and handwriting styles.

\bibliography{references}
\appendix
\section{Correction Prompt and Verifier Procedure}\label{app:method}
This appendix retains the extraction-time prompt and verifier procedure.
The database experiments in Section~\ref{sec:fp} evaluate alternative
group-selection rules separately; they do not replace the deployed connector.

\paragraph{Correction prompt.}
The inputs are $\{D,D_{\rm ocr},T,\hat F,H\}$. The instruction is:
\begin{quote}
For each field you are asked to confirm, look at the page image again and
locate that field on the form; re-read it there rather than only editing the
initial value. Return a list of candidate reads, ordered best first: your
freshest best read, then alternatives that change the character(s) you are
least certain of. Propose distinct values; do not repeat a value whose feedback
in $H$ already shows it was tried.
\end{quote}
The output is a JSON map with one key for each requested field and an ordered
list of candidate strings as its value. The initial extraction and previously
returned verdicts remain available when constructing the next turn.

\paragraph{In-context hints.}
The prompt supplies common confusables:
\begin{center}
\begin{tabular}{@{}lll@{}}
\texttt{O/0/Q/D} & \texttt{I/l/1/L} & \texttt{S/5} \\
\texttt{B/8} & \texttt{G/6} & \texttt{Z/2} \\
\texttt{T/7} & \texttt{A/4} & \texttt{M/N}
\end{tabular}
\end{center}
The instruction explicitly permits substitutions beyond these examples when
the model is uncertain. The hints therefore do not restrict correction to a
fixed edit grammar. Local formatting rules, such as the expected date format,
provide an additional source of feedback.

\paragraph{Same-record verification.}
Algorithm~\ref{alg:verifier} expands the verifier call in
Algorithm~\ref{alg:agent}. Candidate sets include current values, new proposals,
and useful history entries. Invalid formats are rejected before lookup.
The deployment connector exposes \texttt{exists\_policy} and
\texttt{retrieve\_policy}, with analogous SSN and owner-name lookups. These
operations collect candidate records inside the trusted verifier; only verdicts
are returned to the extractor. A candidate assignment
must match one record across its present fields. The separate carrier gate
decides whether the confirmed anchors suffice to advance the document.

\begin{algorithm}[t]
\caption{Same-record candidate verification.}
\label{alg:verifier}
\small
\begin{algorithmic}[1]
\Procedure{VerifyGroup}{$C,H,\hat F$}
  \State $S\gets\textsc{CandidateSets}(\hat F,C,H)$
  \State $R\gets\textsc{RetrieveRecords}(S,H)$
  \State $G\gets\textsc{CandidateGroups}(S)$
  \ForAll{$q\in G$}
    \If{$\exists r\in R:\textsc{Matches}(r,q)$}
      \State append \texttt{found} verdicts for $q$ to $H$
      \State update $\hat F$ with $q$
      \State \Return $(\hat F,H)$
    \EndIf
  \EndFor
  \State $\textsc{RecordFailures}(G,R,H)$
  \State \Return $(\hat F,H)$
\EndProcedure
\end{algorithmic}
\end{algorithm}

\paragraph{Illustrative feedback history.}
A policy read \texttt{P0I5} returns \texttt{not\_found}, while the subsequent
\texttt{P015} returns \texttt{found}. A DOB proposal \texttt{13/40/1956}
returns \texttt{rejected\_format} without a database lookup. A syntactically
valid \texttt{01/03/1956} returns \texttt{exists\_wrong\_record} if it exists
but does not match the established policy context. The subsequent
\texttt{01/08/1956} returns \texttt{found} when it agrees with that record.
These messages describe the submitted candidates; they do not supply the
stored value that the model should propose next.

\section{Supporting Extraction Tables}\label{app:extraction}
Table~\ref{tab:anchor} gives per-anchor field
accuracy; Table~\ref{tab:corrections} illustrates document-reading corrections.
These field metrics are separate from the record-level database simulation.

\begin{table*}[t]
\centering
\small
\begin{tabular}{@{}lcccc@{}}
\toprule
Model & Policy & SSN & DOB & Owner name \\
\midrule
GPT-5.4 & $.69\rightarrow.85$ & $.83\rightarrow.93$ & $.88\rightarrow1.00$ & $.90\rightarrow.98$ \\
GPT-5.5 & $.63\rightarrow.89$ & $.83\rightarrow1.00$ & $.90\rightarrow1.00$ & $.87\rightarrow.96$ \\
Sonnet 4.6 & $.65\rightarrow.82$ & $.78\rightarrow.97$ & $.85\rightarrow1.00$ & $.87\rightarrow.95$ \\
Opus 4.7 & $.67\rightarrow.83$ & $.83\rightarrow1.00$ & $.95\rightarrow.98$ & $.89\rightarrow.98$ \\
Opus 4.8 & $.68\rightarrow.83$ & $.83\rightarrow.92$ & $.92\rightarrow1.00$ & $.88\rightarrow.98$ \\
\bottomrule
\end{tabular}
\caption{Per-anchor field exact match, single-shot $\rightarrow$ agent, on
the 84 vendor forms (five-trial means). Policy numbers remain the hardest
anchor. These are extraction metrics, not document auto-advance rates.}
\label{tab:anchor}
\end{table*}

\begin{table}[t]
\centering
\small
\setlength{\tabcolsep}{3pt}
\begin{tabular}{@{}lll@{}}
\toprule
Field & Initial read & Corrected read \\
\midrule
Policy & \texttt{55-XXX9201} & \texttt{SS-XXX9201} \\
Policy & \texttt{403891XXXX} & \texttt{403B91XXXX} \\
SSN & \texttt{XXX-98-7612} & \texttt{XXX-48-7612} \\
DOB & \texttt{02/19/1968} & \texttt{02/14/1968} \\
First name & Kachel & Rachel \\
Surname & Morgen & Morgan \\
\bottomrule
\end{tabular}
\caption{Illustrative corrections on vendor forms with fabricated values.
Some identifier positions are masked for presentation.}
\label{tab:corrections}
\end{table}

\section{Database Simulation Protocol}\label{app:protocol}
\paragraph{Predictions.}
The simulation uses the GPT-5.4 OCR+VLM agent predictions from the first trial
on the 204 offline forms: the initial extraction and the ordered per-field
candidates proposed in each correction round, up to four after the initial
read. These come from a different run than the hand-filled cost run and the
three-candidate VLM-only ablation; their scores and costs are not pooled. The
same predictions are used in every simulated database rather than
regenerated.

\paragraph{Population databases.}
Each of the 100 databases in Section~\ref{sec:fp} contains exactly two million
records: the 130 source identities of the forms, with unknown source
attributes completed from a seeded population, and generated records. Policy
formats and their frequencies come from the source records; numeric portions
are sampled uniformly without replacement, so generated policies are unique
and disjoint from source policies. Generated SSNs are distinct, syntactically
valid, and disjoint from source SSNs. Ages and sex follow Census Vintage 2024
adult counts (ages 18--95), first names follow SSA frequencies by birth year
and sex, and surnames follow Census 2010 counts, sampled independently of
first name and age; ethnicity, households, and selection into insurance
products are not modeled. Shared keys arise only from sampling: a DOB is
shared by over 99.99\% of records, a first and last name by 35\%, and
DOB+first+last by 0.02\%, while keys combining policy with another field are
unique. Source identities reuse fabricated owners across templates, so SSN and
name keys repeat among them, and two source records share a policy.

\paragraph{Candidate schedule and counting.}
Round zero is the initial extraction from the same run as its correction
candidates. Each subsequent round appends distinct normalized values in recorded
order to cumulative field pools. We enumerate their Cartesian assignments,
preserving each proposed first/surname pair and omitting previously visited
assignments. Original verifier verdicts are not used to accept candidates in
the new database. A complete assignment is accepted only under the
same-record rule in Section~\ref{sec:verifier}; the simulation stops even if
the accepted record is wrong. One check is a distinct, nonblank group/value
query, counted from round zero and cached within the form. An empty group
set abstains without checks. The group budget does not bound the number of
candidate tuples accumulated across rounds.

\paragraph{Selection and evaluation.}
Connected sets of compatible source identities remain in one of five folds.
Selection uses only the other folds' predictions and labels.
Exhaustive search considers schema-compatible subsets of at most three
groups: 93 for a full schema with the eight deployed groups, including
abstention, and 4,992 when all 31 nonempty conjunctions of the five fields
are allowed. All 204 forms enter the
denominator, and missing anchors restrict eligible groups, not forms.

\paragraph{Controls and verification.}
Every distinct group query is checked against SQL, and every form decision
and cached check count is independently reconstructed. A full-column scan
verifies that every record matching any candidate policy is audited. All source and result files
are hash-pinned. Repeated database and configuration evaluations reuse the
same forms and are not independent document samples. The simulation
isolates verification on fixed predictions; it cannot measure how a new
database's feedback would alter future LLM proposals.

\section{Extended Related Work}\label{app:related}

\subsection{IDP and Handwriting Recognition}\label{app:related-idp}
Document understanding has advanced from layout-aware pretraining
\citep{layoutlm,layoutlmv3} to OCR-free and universal document readers
\citep{donut,udop,pix2struct}, with standard extraction benchmarks measuring
progress \citep{funsd,sroie,docvqa}. Specialized OCR and OCR-2.0 systems
further improve handwritten and document reading
\citep{trocr,nougat,gotocr2,deepseekocr}, but handwriting remains difficult in
production forms \citep{iam}. Post-OCR processing addresses errors remaining
after recognition \citep{postocr}. Because real handwritten business documents
are scarce and privacy-sensitive, synthetic handwritten-text generation is
often used to create labeled training and evaluation data, from early
recurrent stroke synthesis \citep{graves2013} to GAN, transformer, and diffusion
methods \citep{scrabblegan,ganwriting,hwt,vatr,vatrpp,wordstylist,onedm,diffusionpen};
we use this line of work to render the synthetic (P1) corpus
(Section~\ref{sec:deploy}). These methods improve how a value is read. In
deployed IDP, however, the value is useful only if it satisfies the business
predicate downstream: a database lookup, registry check, checksum, or
record-linkage decision \citep{fellegisunter,christen,ditto,mudgal2018,narayan2022}.
Self-Correcting IDP therefore changes the usual ordering from ``extract, then
validate'' to verifier-guided extraction, where a failed validation becomes a
signal to re-read the document.

\subsection{Verifier-in-the-Loop Generation}\label{app:related-verifiers}
LLMs can revise their own outputs via iterative self-feedback
(\textsc{Self-Refine}, \citealp{selfrefine}; \textsc{Reflexion},
\citealp{reflexion}) or trained correctors \citep{welleck2023}. However,
intrinsic self-correction without an independent signal does not reliably
improve accuracy and can degrade it \citep{cannotselfcorrect,kamoi2024,pan2024}.
Tool-grounded critique \citep{critic}, retrieval-verified revision
\citep{rarr,cove}, and execution-feedback code agents \citep{chen2023selfdebug}
provide external feedback. The generator--verifier paradigm also includes
outcome and process reward models \citep{cobbe2021,lightman2023}, best-of-$N$
selection, self-consistency \citep{selfconsistency}, and rejection sampling
\citep{raft,star}, alongside tool-using agents \citep{react,toolformer}.
Learned reward models can be overoptimized \citep{gao2023}. Related work also
studies retrieval-augmented generation \citep{rag} and abstention on
unanswerable questions \citep{squad2}. Our verifier applies an explicit
business predicate rather than a learned reward or generated critique. The
record check returns exact match/no-match feedback without exposing a stored
target value; the surrounding interface also reports format and record-context
failures. We evaluate wrong-record acceptance empirically rather than treating
database membership as an unconditional correctness guarantee
(Section~\ref{sec:fp}).

\subsection{Selective Prediction and Business-Process Validation}\label{app:related-selective}
Selective prediction \citep{geifman} and conformal methods \citep{angelopoulos}
study when a system should answer or abstain, typically from a calibrated
confidence score \citep{guo2017} or the model's verbalized uncertainty
\citep{kadavath2022,lin2022,xiong2024}. In production IDP, however, the
abstention predicate is often defined by the business process: a document can
proceed only if its extracted anchors satisfy a registry, business rule, or
record lookup. Our approach is complementary to score-based abstention. We
query that operational predicate during extraction and use its verdict as the
processability signal consumed by the business gate.

\end{document}